\RequirePackage{fix-cm}
\documentclass{article}
\usepackage{iclr2027_conference,times}
\usepackage[T1]{fontenc}
\usepackage[utf8]{inputenc}
\usepackage{microtype,graphicx,booktabs,tabularx,array,float,needspace}
\usepackage{xurl}
\usepackage[hidelinks,hypertexnames=false]{hyperref}
\usepackage{amsmath,amssymb,mathtools}
\usepackage{tikz,helvet}
\usetikzlibrary{arrows.meta,calc}
\newcommand{\E}{\mathbb{E}}
\newcommand{\KL}{D_{\mathrm{KL}}}
\newcommand{\JS}{D_{\mathrm{JS}}}

\newcommand{\UCMDL}{\textsc{UCMDL}}
\newcommand{\norm}[1]{\left\lVert #1\right\rVert}
\newcolumntype{Y}{>{\raggedright\arraybackslash}X}

\hypersetup{
  pdftitle={Hierarchical Causal Distillation: Selecting Sufficient Causal Supervision},
  pdfauthor={Jacqueline C.K. Lam, Victor O.K. Li, Yang Han, Tingyu Mo, Jon Crowcroft}
}
\title{Hierarchical Causal Distillation:\\Selecting Sufficient Causal Supervision}
\author{%
  \parbox[t]{\dimexpr\linewidth-2\tabcolsep\relax}{\raggedright
    \mbox{\href{https://openreview.net/profile?id=~Jacqueline_C.K._Lam1}{Jacqueline C.K. Lam}\textsuperscript{1,*}},\enspace
    \mbox{\href{https://openreview.net/profile?id=~Victor_O.K._Li1}{Victor O.K. Li}\textsuperscript{2,1,*}},\enspace
    \mbox{\href{https://openreview.net/profile?id=~Yang_Han8}{Yang Han}\textsuperscript{3,1}},\enspace
    \mbox{\href{https://openreview.net/profile?id=~Tingyu_Mo1}{Tingyu Mo}\textsuperscript{4}},\enspace
    \mbox{\href{https://openreview.net/profile?id=~Jon_Crowcroft1}{Jon Crowcroft}\textsuperscript{5}}\\[0.6ex]
    \normalfont\small
    \textsuperscript{1}ElohaX Ltd\\
    \textsuperscript{2}The Hong Kong University of Science and Technology (Guangzhou)\\
    \textsuperscript{3}The Chinese University of Hong Kong\\
    \textsuperscript{4}The University of Hong Kong\\
    \textsuperscript{5}The University of Cambridge\\[0.6ex]
    \textsuperscript{*}Corresponding authors\\
    Jacqueline C.K. Lam (\href{mailto:lajacob@elohax.ai}{lajacob@elohax.ai})\\
    Victor O.K. Li (\href{mailto:vli@hkust-gz.edu.cn}{vli@hkust-gz.edu.cn}, \href{mailto:vli@elohax.ai}{vli@elohax.ai})
  }%
}
\iclrfinalcopy

\begin{document}
\maketitle
\lhead{Preprint}
\begin{abstract}
Distilling a large language model (LLM) requires choosing which aspects of its computation a smaller student should preserve. A student can match its teacher's answers yet respond differently when an intermediate value changes. We introduce Hierarchical Causal Distillation (HCD) to select supervision that preserves the teacher's responses. HCD trains students with different combinations of supervision on answers, reasoning programs, their circuits, and internal states. All candidates face the same intervention requirements. Among those that meet the requirements, Unified Causal Minimum Description Length (UCMDL) selects the shortest joint description of the teacher's computation and its correspondence to the student. We give a finite-family confidence bound for this selection rule. On two controlled transformers with known programs, behavioral, program, and circuit supervision ($BPC$) yielded the shortest descriptions that met the empirical thresholds. Across seven arithmetic and medical-domain tasks with a 27B teacher and 2B students, $BPC$ matched the teacher most closely on average, ahead of DIITO and Circuit Distillation. Answer matching alone never preserved all four required responses. Simpler combinations nevertheless sufficed on some tasks, including students that used a reasoning step correctly without direct supervision on that step. These findings suggest a principle for distilling large language models: test which reasoning behaviors a smaller model already preserves, and use that evidence to decide what to teach it.
\end{abstract}

\section{Introduction}
\label{sec:introduction}
Distillation requires deciding what a smaller student should preserve from its teacher. Output objectives transfer predictions \citep{hinton2015}; representation and intervention objectives constrain the computation that produces them \citep{sun2019,wu2022,wadhwa2025}. Ordinary agreement leaves open how the student will respond when an intermediate quantity, computational route, or internal state changes. Yet different internal realizations can preserve the same required responses. This motivates a central question: \emph{which causal constraints are sufficient for faithful distillation?}

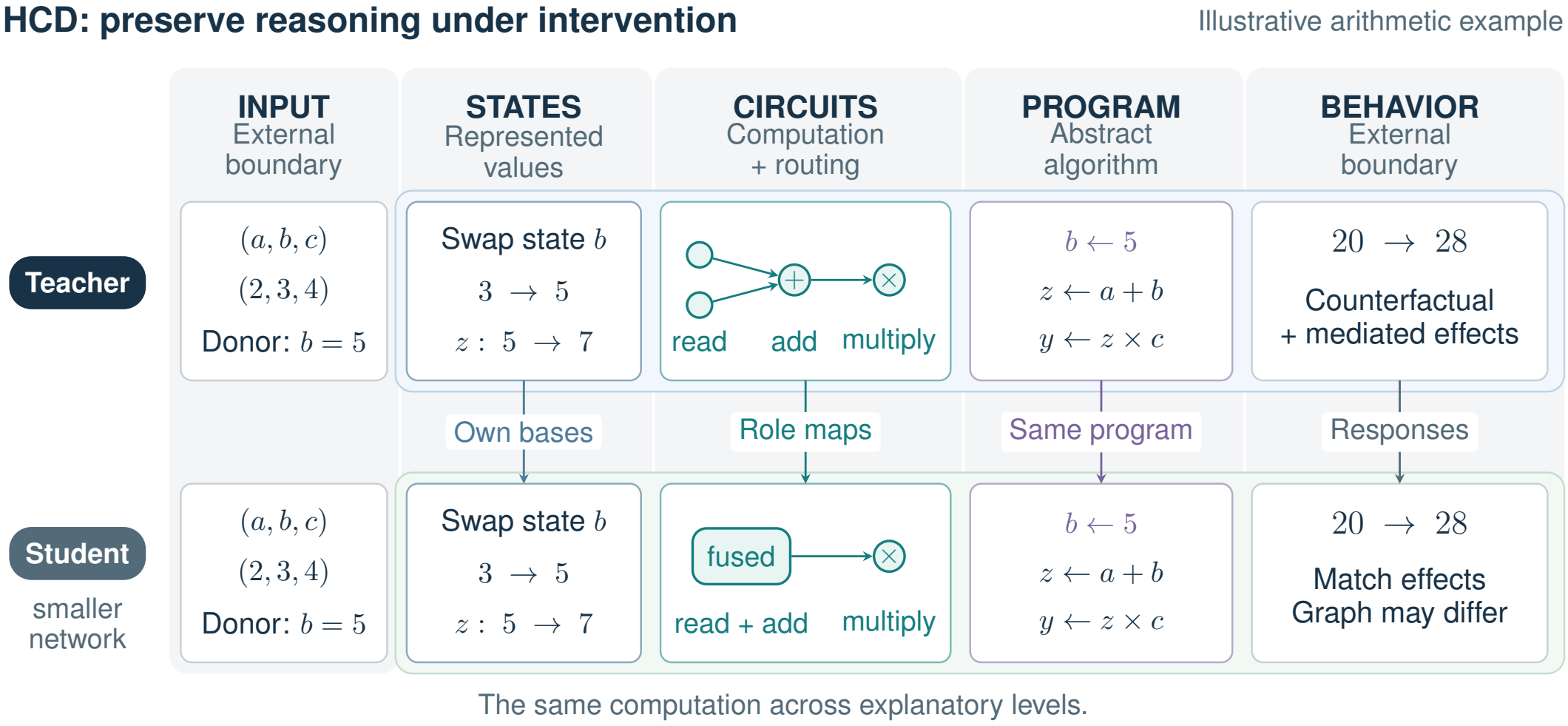
\begin{figure}[t]
\centering
\resizebox{\linewidth}{!}{
\begingroup%
\definecolor{HCDInk}{HTML}{183247}%
\definecolor{HCDMuted}{HTML}{536A78}%
\definecolor{HCDRule}{HTML}{C8D0D6}%
\definecolor{HCDPanel}{HTML}{F3F5F6}%
\definecolor{HCDTeacherWash}{HTML}{F1F7FD}%
\definecolor{HCDTeacherRule}{HTML}{BFD3E7}%
\definecolor{HCDStudentWash}{HTML}{F2F8F4}%
\definecolor{HCDStudentRule}{HTML}{C7DCCF}%
\definecolor{HCDState}{HTML}{497B9A}%
\definecolor{HCDCircuit}{HTML}{157D80}%
\definecolor{HCDCircuitBg}{HTML}{E9F5F2}%
\definecolor{HCDProgram}{HTML}{77639B}%
\tikzset{%
  hcd overview text/.style={font=\sffamily\fontsize{10.5}{12}\selectfont,%
    text=HCDInk,align=center,inner sep=0pt},%
  hcd overview heading/.style={hcd overview text,%
    font=\sffamily\bfseries\fontsize{11}{12}\selectfont},%
  hcd overview sub/.style={hcd overview text,text=HCDMuted,%
    font=\sffamily\fontsize{10}{11}\selectfont},%
  hcd overview card/.style={rounded corners=4pt,fill=white,%
    draw=HCDRule,line width=.65pt},%
  hcd overview badge/.style={rounded corners=8pt,fill=HCDInk,%
    minimum width=49pt,minimum height=19pt,inner sep=0pt,%
    font=\sffamily\bfseries\fontsize{10}{11}\selectfont,text=white},%
  hcd overview link/.style={-{Stealth[length=3.5pt,width=3.5pt]},%
    line width=.75pt},%
  hcd overview circuit/.style={hcd overview link,draw=HCDCircuit},%
  hcd overview unit/.style={circle,draw=HCDCircuit,fill=HCDCircuitBg,%
    line width=.9pt,minimum size=11pt,inner sep=0pt,%
    font=\fontsize{10}{10}\selectfont,text=HCDCircuit},%
  hcd overview map/.style={hcd overview sub,fill=white,%
    rounded corners=2pt,inner xsep=3pt,inner ysep=2.5pt}%
}%
\begin{tikzpicture}[x=1pt,y=1pt]
  \path[use as bounding box] (0,0) rectangle (560,260);

  \node[hcd overview heading,anchor=west,
    font=\sffamily\bfseries\fontsize{12.5}{14}\selectfont]
    at (0,250) {HCD: preserve reasoning under intervention};
  \node[hcd overview sub,anchor=east] at (560,250)
    {Illustrative arithmetic example};

  \foreach \left/\right in {60/142,143/233,234/344,345/445,446/560} {
    \path[rounded corners=6pt,fill=HCDPanel]
      (\left,17) rectangle (\right,234);
  }
  \path[rounded corners=6pt,fill=HCDTeacherWash,
    draw=HCDTeacherRule,line width=.65pt] (141,118) rectangle (560,190);
  \path[rounded corners=6pt,fill=HCDStudentWash,
    draw=HCDStudentRule,line width=.65pt] (141,17) rectangle (560,89);

  \node[hcd overview badge] at (27,157) {Teacher};
  \node[hcd overview badge,fill=HCDMuted] at (27,60) {Student};
  \node[hcd overview sub] at (27,35) {smaller\\network};

  \node[hcd overview heading] at (101,220) {INPUT};
  \node[hcd overview sub] at (101,204) {External\\boundary};
  \node[hcd overview heading] at (187,220) {STATES};
  \node[hcd overview sub] at (187,204) {Represented\\values};
  \node[hcd overview heading] at (288,220) {CIRCUITS};
  \node[hcd overview sub] at (288,204) {Computation\\+ routing};
  \node[hcd overview heading] at (394,220) {PROGRAM};
  \node[hcd overview sub] at (394,204) {Abstract\\algorithm};
  \node[hcd overview heading] at (501,220) {BEHAVIOR};
  \node[hcd overview sub] at (501,204) {External\\boundary};

  \foreach \bottom in {122,21} {
    \path[hcd overview card] (64,\bottom) rectangle ++(74,64);
  }
  \foreach \cy in {172,71} {
    \node[hcd overview text] at (101,\cy) {$(a,b,c)$};
    \node[hcd overview text] at (101,\cy-18) {$(2,3,4)$};
    \node[hcd overview text] at (101,\cy-36) {Donor: $b=5$};
  }

  \foreach \bottom in {122,21} {
    \path[hcd overview card,draw=HCDState!65]
      (145,\bottom) rectangle ++(84,64);
  }
  \foreach \cy in {172,71} {
    \node[hcd overview text] at (187,\cy) {Swap state $b$};
    \node[hcd overview text] at (187,\cy-18) {$3\;\to\;5$};
    \node[hcd overview text] at (187,\cy-36) {$z:\;5\;\to\;7$};
  }

  \foreach \bottom in {122,21} {
    \path[hcd overview card,draw=HCDCircuit!55]
      (236,\bottom) rectangle ++(104,64);
  }
  \node[hcd overview unit,minimum size=9pt] (readA) at (250,167) {};
  \node[hcd overview unit,minimum size=9pt] (readB) at (250,149) {};
  \node[hcd overview unit] (add) at (284,158) {$+$};
  \node[hcd overview unit] (multiplyT) at (318,158) {$\times$};
  \draw[hcd overview circuit] (readA) -- (add);
  \draw[hcd overview circuit] (readB) -- (add);
  \draw[hcd overview circuit] (add) -- (multiplyT);
  \node[hcd overview sub,text=HCDCircuit] at (250,136) {read};
  \node[hcd overview sub,text=HCDCircuit] at (284,136) {add};
  \node[hcd overview sub,text=HCDCircuit] at (318,136) {multiply};

  \node[rounded corners=5pt,draw=HCDCircuit,fill=HCDCircuitBg,
    line width=.9pt,minimum width=35pt,minimum height=20pt,
    inner sep=0pt,hcd overview sub,text=HCDCircuit] (fused) at (265,59) {fused};
  \node[hcd overview unit] (multiplyS) at (318,59) {$\times$};
  \draw[hcd overview circuit] (fused) -- (multiplyS);
  \node[hcd overview sub,text=HCDCircuit] at (265,35) {read + add};
  \node[hcd overview sub,text=HCDCircuit] at (318,35) {multiply};

  \foreach \bottom in {122,21} {
    \path[hcd overview card,draw=HCDProgram!55]
      (347,\bottom) rectangle ++(94,64);
  }
  \foreach \cy in {172,71} {
    \node[hcd overview text,text=HCDProgram] at (394,\cy) {$b\leftarrow5$};
    \node[hcd overview text] at (394,\cy-18) {$z\leftarrow a+b$};
    \node[hcd overview text] at (394,\cy-36) {$y\leftarrow z\times c$};
  }

  \foreach \bottom in {122,21} {
    \path[hcd overview card] (448,\bottom) rectangle ++(106,64);
  }
  \node[hcd overview text,font=\fontsize{12}{14}\selectfont] at (501,172)
    {$20\;\to\;28$};
  \node[hcd overview text] at (501,145) {Counterfactual\\+ mediated effects};
  \node[hcd overview text,font=\fontsize{12}{14}\selectfont] at (501,71)
    {$20\;\to\;28$};
  \node[hcd overview text] at (501,44) {Match effects\\Graph may differ};

  \foreach \cx/\tone/\labeltext in {
    187/HCDState/Own bases,
    288/HCDCircuit/Role maps,
    394/HCDProgram/Same program,
    501/HCDMuted/Responses} {
    \draw[hcd overview link,draw=\tone] (\cx,122) -- (\cx,85);
    \node[hcd overview map,text=\tone] at (\cx,103.5) {\labeltext};
  }

  \node[hcd overview sub] at (280,5)
    {The same computation across explanatory levels.};
\end{tikzpicture}%
\endgroup%
}
\caption{HCD's explanatory levels for $z=a+b$, $y=zc$. On input $(2,3,4)$, replacing the represented value $b=3$ with donor value $5$ changes $z:5\to7$ and $y:20\to28$. Each model uses its own donor states and bases. A single circuit component can perform several operations, as the student's combined read and add operation illustrates. Vertical arrows denote cross-model correspondences. The columns show the representation, circuit, program, and response associated with one semantic intervention. Evaluation compares counterfactual outputs and required route-mediated effects.}
\label{fig:overview}
\end{figure}

Consider a teacher that computes $z=a+b$ and then $y=zc$ (Figure~\ref{fig:overview}). Matching ordinary answers constrains the final product. Replacing $z$ tests its downstream use; blocking a route carrying $z$ tests the role of that route. Substituting a broader internal state probes an additional correspondence. These tests let us ask whether program and circuit supervision already preserves a required state response or whether the student needs a separate state objective.

\emph{Hierarchical Causal Distillation} (HCD) treats supervision as a choice among independently trained students. Behavior ($B$), program ($P$), circuit ($C$), and state ($S$) objectives specify what the student practices. Common intervention tests specify what each student must preserve. A student can therefore pass a test for a response it never practiced directly. In the controlled study, Unified Causal Minimum Description Length (\UCMDL{}) ranks qualifying teacher--student correspondences. In the pretrained study, we ask whether fewer supervised response families suffice at fixed intervention sites.

Our controlled experiments use transformers compiled from known programs with Tracr \citep{lindner2023}. HCD selected program-and-circuit supervision ($BPC$) on both tasks. Where the task also required a response to a state intervention, the student preserved that response without a separate state objective. For a 27B teacher and 2B students, we compared seven HCD settings with DIITO and Circuit Distillation across seven arithmetic and medical-domain tasks. All students practiced writing down intermediate steps. With the same number of teacher answer targets per task, $BPC$ matched the teacher most closely on average. Answer matching alone never met every requirement. On a task where students already used the written intermediate correctly, adding circuit supervision alone sufficed. On a biomarker classification task, students could answer every ordinary question correctly yet ignore a change to the intermediate. Program supervision taught them to use that change.

\paragraph{Novelty and contributions.}
Our novelty lies in formulating causal supervision as a selection problem: which combination of objectives yields a compact teacher--student correspondence that preserves the required intervention responses? Our contributions are threefold. \emph{First}, we introduce HCD's partial order of behavioral, program, circuit, and state supervision. It separates the objectives used to train a student from the common causal requirements used to evaluate it, making supervision granularity an explicit choice. \emph{Second}, we formulate \UCMDL{} to select the shortest adequate joint description of a teacher mechanism and its correspondence to the student. A finite-family confidence bound defines adequacy for the selected trained realization under the specified intervention distributions. \emph{Third}, our experiments show why it matters to test what a student has learned: a student can preserve a required response without direct supervision, while high answer accuracy can conceal a failure to use a reasoning step as the teacher does.

\section{Related Work}
\label{sec:related}
\paragraph{Reasoning-oriented distillation.}
Teacher rationales can supervise smaller models \citep{hsieh2023step}, while recent methods emphasize key reasoning steps \citep{feng2024keypoint}, use executable programs to check generated solutions \citep{zhu2024pad}, or augment training with counterfactual inputs and diverse rationales \citep{feng2024counterfactual}. These works enrich the examples or traces supplied to the student. HCD asks which responses to interventions \emph{inside} the teacher and student must be preserved, then compares objective sets against that common requirement. Input-level counterfactual augmentation and internal causal substitution address different questions.

\paragraph{Causal distillation.}
Knowledge distillation transfers output distributions and can also match intermediate representations \citep{hinton2015,sun2019}. Interchange Intervention Training encourages neural computations to follow an abstract causal model \citep{geiger2022}. DIITO applies interchange interventions to aligned hidden states and trains the student to match the teacher's intervened outputs \citep{wu2022}. Circuit Distillation aligns representations of functionally corresponding circuit components \citep{wadhwa2025}. These approaches specify an internal correspondence as part of the objective. HCD compares supervision configurations under common intervention requirements and selects an adequate realized correspondence by description length.

\paragraph{Causal abstraction and circuit testing.}
Causal abstraction relates computations through their responses to interventions \citep{rubenstein2017,geiger2025foundation}. Distributed Alignment Search learns correspondences between abstract variables and neural subspaces \citep{geiger2024}, while circuit discovery and testing examine whether selected routes preserve behavior and how localized they are \citep{conmy2023,shi2024circuit}. Unrestricted alignment maps can make an abstraction uninformative \citep{sutter2025dilemma}. HCD specifies a correspondence family before selection and includes its description in the objective. It seeks a compact cross-model relation that satisfies the task's intervention requirements.

\paragraph{Description length and controlled models.}
Minimum description length compares models through concise descriptions \citep{rissanen1978,grunwald2007}, including descriptions of causal structure \citep{wendong2025}. \UCMDL{} describes a teacher's relevant computation jointly with the correspondence that relates it to a student. Tracr compiles RASP programs into transformers with known computational structure \citep{weiss2021,lindner2023}. This setting supports direct evaluation of how supervision granularity affects the transfer of specified causal dependencies.

\Needspace{8\baselineskip}
\section{Hierarchical Causal Distillation}
\label{sec:method}
Given a teacher, a student architecture, and a set of required responses, HCD trains a separate student for each combination of supervision objectives. It tests the students against the same requirements and selects a compact realization among those that qualify. The framework separates three decisions: which responses define success, which objectives train the student, and which adequate correspondence has the shortest description.

\subsection{A Hierarchy of Causal Supervision}
\label{sec:hierarchy}
A \emph{program} specifies semantic intermediate variables and their updates. A \emph{circuit} comprises neural operations and routes that realize those updates. A \emph{state} is an internal representation at a specified model site. Table~\ref{tab:supervision} summarizes the corresponding supervision objectives. Behavioral supervision is included throughout.

\begin{table}[H]
\centering\small
\caption{Information supplied by each supervision objective. In the controlled study, $P$ also supervises semantic intermediate values. The $S$ objective adds a distinct family of state-intervention response targets.}
\label{tab:supervision}
\begin{tabularx}{\linewidth}{@{}p{0.17\linewidth}YY@{}}
\toprule
Objective & What the student matches & Example for $z=a+b$, $y=zc$ \\
\midrule
Behavior ($B$) & Ordinary teacher outputs and task-specific answer constraints & Predict $y$ on the original input. \\
Program ($P$) & Responses under semantic intermediate substitutions & Replace $z$ and recompute the answer. \\
Circuit ($C$) & Responses to interventions on computational routes & Block a route carrying $z$ and compare its effect. \\
State ($S$) & Responses to additional internal-state substitutions & Substitute a specified internal state and match the response. \\
\bottomrule
\end{tabularx}
\end{table}

The controlled study tests these branches of the supervision hierarchy:
\begin{equation}
B\;\longrightarrow\;BP\;\longrightarrow\;
\left\{\begin{array}{c}BPC\\BPS\end{array}\right\}
\;\longrightarrow\;BPCS.
\label{eq:hierarchy}
\end{equation}
Each arrow adds a supervision objective. This is a partial order: $BPC$ and $BPS$ extend $BP$ with different constraints. Candidates are trained independently and assessed against common requirements.

A task uses branches with meaningful intervention families. Behavioral KD ($B$) is eligible whenever it meets all requirements. Program supervision already uses semantic internal correspondences; $S$ adds response targets from a distinct state-intervention family, supporting the $BPS$ and $BPCS$ branches. The pretrained study also tests $BC$ and $BS$, which isolate what circuit or state supervision adds to ordinary answer matching.

\subsection{Common Behavioral and Interventional Requirements}
\label{sec:requirements}
Each intervention specifies an abstract change and a model-specific correspondence that realizes it inside the teacher or student. The teacher correspondence defines the reference response. Student correspondences may use different sites or coordinates within a common permitted family. This allows models with different internal dimensions to express the same required causal relationship.

Let $q_m^j$ denote model $m$'s answer distribution after intervention $j$, with $j=0$ denoting a prediction without intervention. The query and model-specific correspondence are implicit in this notation. For normalized Jensen--Shannon divergence $J(p,q)=\JS(p,q)/\ln2\in[0,1]$, the controlled-study response errors are
\begin{equation}
D_B(T,S)=\E_x J(q_T^0,q_S^0),\qquad
D_k(T,S)=\E_{\xi\sim\mu_k}J(q_T^j,q_S^j),\quad k\in\{P,C,S\}.
\label{eq:fidelity}
\end{equation}
Here $\xi=(x_b,x_d,j)$ is an intervention query and $\mu_k$ its sampling distribution. Lower error indicates closer agreement. A task fixes its required criteria $\mathcal K$ and tolerances $\tau_k$ before comparison. We write $D_k(c)$ when making the dependence on a realized student and its correspondence explicit.

The general definition of program adequacy can include agreement with an executable program and the accuracy of decoded intermediate values. The empirical controlled selection rule and the separately reported readout diagnostic are specified in Section~\ref{sec:setup}. A semantic readout tests whether a representation encodes the required value; $D_S$ tests the answer produced after a state substitution. Program supervision can therefore contain semantic-state targets while a distinct state-intervention objective remains optional. Appendix~\ref{app:objectives} defines both errors and their aggregation.

Thus a $BPC$ student can be required to satisfy a state-intervention criterion. This evaluates its responses on an additional intervention family under the common correspondence-fitting procedure. The pretrained comparison measures total variation on all four response families at specified model sites (Section~\ref{sec:setup}).

\subsection{Supervision Objectives}
\label{sec:training}
\paragraph{Program supervision.}
Program interventions replace a semantic intermediate variable and recompute its descendants. The teacher correspondence is validated against the executable program. In the controlled study, the student learns from the resulting program answer and required semantic intermediate values. In the language-model study, $P$ trains the student to match the teacher's answer distribution after an intermediate value is replaced.

Each model substitutes a donor representation from its own computation at the site assigned to the semantic variable. For base and donor activations $h_m^b,h_m^d$ and an orthonormal correspondence basis $U_{m,v}$ for variable $v$, the substitution is
\begin{equation}
\widetilde h_m^b=h_m^b+U_{m,v}U_{m,v}^{\mathsf T}(h_m^d-h_m^b),
\qquad U_{m,v}^{\mathsf T}U_{m,v}=I.
\label{eq:swap}
\end{equation}
The intervention replaces the selected coordinates while preserving their orthogonal complement. The model then recomputes downstream activations to produce the intervened answer. A semantic readout assesses the value encoded at the assigned site; the model's own computation determines its effect on the answer. This construction permits different teacher and student dimensions while preserving a common semantic intervention. Appendix~\ref{app:objectives} specifies joint substitutions and the complete losses.

\paragraph{Circuit supervision.}
Circuit supervision matches responses when computational routes associated with the program are changed. The general objective can also match how blocking a route alters the effect of a program intervention. For model $m$, intervention $j$, and a block $B_R$ on roles $R$, this effect is
\begin{equation}
M_{m,R}=(q_m^j-q_m^0)-(q_m^{j,B_R}-q_m^{0,B_R}).
\label{eq:circuit-contrast}
\end{equation}
The first difference measures the intervention's effect with routes intact; the second measures its effect with those routes blocked. Their contrast measures the intervention-by-block interaction under the specified reference policy. Appendix~\ref{app:objectives} distinguishes this full objective from the teacher's answers after a circuit was blocked, which served as training targets in the experiments.

\paragraph{State supervision.}
State supervision matches responses under an additional internal-state substitution family. For frequency sorting, this family includes joint substitutions beyond the single-variable program training distribution. It supplies the alternative $BPS$ branch in Eq.~\eqref{eq:hierarchy}.

For a supervision configuration $h$, the training objective is
\begin{equation}
\mathcal L_h=\mathcal L_B+
\sum_{\ell\in h\setminus\{B\}}\lambda_\ell\mathcal L_\ell+
\lambda_{\rm map}\Omega(\Phi_S).
\label{eq:total}
\end{equation}
The behavioral term $\mathcal L_B$ combines ordinary output distillation with task-specific answer constraints. The correspondence $\Phi_S$ relates the student to the required semantic variables and circuit roles; $\Omega$ regularizes its learned readouts when used. Appendix~\ref{app:objectives} specifies the controlled-study objectives and intervention operators. Appendix~\ref{app:llm-experiments} gives the language-model query construction and metrics. Evaluation correspondences are estimated within the same permitted family for all methods, using examples separate from final evaluation.

\subsection{Selecting a Compact Adequate Realization}
\label{sec:selection}
A realization $c=(h,S,a,\Phi_S)$ combines a supervision configuration $h$, a trained student $S$, a teacher causal description $a=(P,\mathcal C_T,\Phi_T)$, and a student correspondence $\Phi_S$. The teacher description contains the semantic program $P$, its retained circuit $\mathcal C_T$, and the map $\Phi_T$ relating program variables and circuit roles to the teacher. \UCMDL{} measures the joint description length
\begin{equation}
L_{\rm UC}(c)=
\underbrace{L(P,\mathcal C_T,\Phi_T\mid T)}_{\text{teacher description}}+
\underbrace{L(\Phi_S\mid a,S)}_{\text{student correspondence}}.
\label{eq:ucode}
\end{equation}
With model weights and task requirements as side information, the code measures causal-description and correspondence complexity. Appendix~\ref{app:ucode} describes the coding scheme.

Let $\mathcal F$ be the evaluated realizations for a task and student architecture, using validated teacher descriptions. HCD first forms the adequate set
\begin{equation}
\mathcal F_{\rm adq}=\left\{c\in\mathcal F:\overline D_k(c)\leq\tau_k\ \text{for every }k\in\mathcal K\right\},
\label{eq:adequate-set}
\end{equation}
where $\overline D_k$ is an upper confidence bound on a required error. The intervention families, permitted correspondences, and tolerances are shared across candidates. For a nonempty adequate set, HCD selects
\begin{equation}
c^*\in\arg\min_{c\in\mathcal F_{\rm adq}}L_{\rm UC}(c).
\label{eq:selection}
\end{equation}
When the adequate set is empty, the procedure reports that no candidate meets the specified requirements. Appendix~\ref{app:selection} gives the finite-family confidence bound. Selection and final evaluation use disjoint data.

\paragraph{Finite-family adequacy guarantee.}
Condition on teacher validation, student training, and alignment fitting, and fix the finite candidate family before examining selection data. For $M=|\mathcal F|$ realizations, $K=|\mathcal K|$ bounded criteria, and $n_k$ independent observations for criterion $k$, use
\begin{equation}
\overline D_k(c)=\min\left\{1,\widehat D_k(c)+
\sqrt{\frac{\ln(MK/\delta)}{2n_k}}\right\}.
\label{eq:selectionbound}
\end{equation}
Hoeffding's inequality and a union bound give simultaneous coverage of all candidate--criterion pairs with probability at least $1-\delta$. Thus selecting the shortest candidate whose upper bounds meet every tolerance retains the adequacy guarantee under the specified intervention distributions. The guarantee concerns the selected trained realization. Each newly trained student requires a separate evaluation. Appendix~\ref{app:selection} gives the derivation and sampling conditions.

\paragraph{Shared correspondence estimation.}
In the controlled study, we use separate data after training to fit each correspondence without changing the student's weights. All configurations, including behavioral KD, use the same permitted sites, ranks, and readout family. We use these same correspondences throughout selection.

Additional supervision can yield a simpler correspondence, and one configuration can yield correspondences of different complexity. HCD selects the shortest adequate realization within the evaluated family.

\section{Experimental Setup}
\label{sec:setup}
The controlled study asks whether description length distinguishes empirically adequate alignments to a known program. The pretrained study asks whether a simpler training objective passes four response tests on independent pairs. Tables~\ref{tab:llm-results} and~\ref{tab:llm-runs} distinguish mean fidelity of a fixed method from held-out adequacy after selection.

\subsection{Controlled Transformers}
We use two RASP programs compiled by Tracr \citep{weiss2021,lindner2023}: count-less-frequency and frequency sorting. Both operate on length-six sequences over four symbols, with program-defined semantic variables and intervention sites. Students preserve teacher depth with narrower residual streams: 12 versus 29 dimensions for count-less-frequency and 32 versus 82 for sorting. Each task uses 12,000 training queries and 2,048 queries for each of alignment, development, selection, and testing. Complete base sequences are partitioned before donor pairing, and sampled queries may reuse sequences within a partition. Appendix~\ref{app:experiments} provides the model, data, and optimization details.

Table~\ref{tab:selection} lists the candidate configurations and common response requirements. We based empirical selection on teacher--student response errors alone: a map passed if every required response error was at most 0.05 in every mask stratum. We report semantic readout error separately. We also apply Eq.~\eqref{eq:selectionbound} to the response criteria. We evaluate the trained students on separate selection and test examples without further training. On frequency sorting, the four levels with program supervision each received 4,000 training updates; the behavioral baseline received 10,000--14,000 under the same stopping rule.

\begin{table}[htbp]
\centering\small
\caption{Controlled-study requirements and candidate supervision configurations. Every configuration for a task is assessed against the same required response families.}
\label{tab:selection}
\begin{tabularx}{\linewidth}{@{}p{0.34\linewidth}p{0.22\linewidth}Y@{}}
\toprule
Task & Required response families & Supervision configurations \\
\midrule
Count-less-frequency & $B,P,C$ & $B$, $BP$, $BPC$ \\
Frequency sorting & $B,P,C,S$ & $B$, $BP$, $BPC$, $BPS$, $BPCS$ \\
\bottomrule
\end{tabularx}
\end{table}

\subsection{Arithmetic and Medical Reasoning with Pretrained Language Models}
We distill a Qwen3.5-27B teacher into Qwen3.5-2B students \citep{qwen2026} on seven tasks chosen so that we can change an intermediate result and compute the resulting answer exactly (Table~\ref{tab:math-families}). We generated the four arithmetic tasks from calculation patterns like those in GSM8K \citep{cobbe2021}, SVAMP \citep{patel2021svamp}, and MathQA \citep{amini2019mathqa}.

The three medical tasks use different kinds of reasoning. Our simulated Alzheimer's biomarker task combines amyloid and tau status using the A and T categories of the NIA--AA research framework \citep{jack2018atn}. Our synthetic scoring task uses the multiple-choice format of MedQA \citep{jin2021medqa} with a threshold rule we designed. For mean arterial pressure, we train on generated blood pressure readings and evaluate on original questions from MedCalc-Bench \citep{khandekar2024medcalc}.

Each family computes an intermediate value $z=f(a,b)$ and a final answer $y=g(z,c)$ (Table~\ref{tab:math-families}). A base question is paired with a donor question. The program counterfactual inserts the donor's intermediate value into the base question's final step: $y_{\rm cf}=g_{\rm base}(z_{\rm donor},c_{\rm base})$. Each model first writes down its intermediate result, then answers a four-choice question. We change the activation at the written intermediate and check the new answer against the task rule in both directions of each pair.

\begin{table}[htbp]
\centering\small
\caption{Pretrained tasks and their answer rules. The program intervention replaces the written intermediate $z$. The state intervention also replaces the context $c$ using a second donor.}
\label{tab:math-families}
\begin{tabularx}{\linewidth}{@{}lYYl@{}}
\toprule
Task family & Intermediate $z$ & Context $c$ & Answer rule \\
\midrule
Sum--multiply & $a+b$ & Multiplier & $zc$ \\
Difference--multiply & $a-b$ & Multiplier & $zc$ \\
Sum--divide & $a+b$ & Divisor & $z/c$ \\
Maximum--add & $\max(a,b)$ & Addend & $z+c$ \\
Amyloid/tau profile & Amyloid status & Tau measurement & Combine A and T status \\
Medical scoring rule & $a-b$ & Score offset & $2z+c$ if $z\geq8$, else $z+c$ \\
Mean arterial pressure & Pulse pressure & Diastolic pressure & $c+z/3$ \\
\bottomrule
\end{tabularx}
\end{table}

For example, a sum--multiply base with $(a,b,c)=(3,4,5)$ has $z=7$ and answer $35$. A donor with $(8,4,3)$ has $z=12$ and answer $36$. Substituting $z=12$ into the base's final step gives the counterfactual answer $60$.

\paragraph{Identifying causal correspondences.}
On separate pairs we tested whether substituting a donor's activation at the written intermediate changed the answer as the task rule predicted, and whether blocking a downstream circuit weakened that effect. For the state test, we also substituted the representation of a second donor's context, such as the divisor in Table~\ref{tab:math-families}. Each model supplied its own activations. All students for a task were evaluated at the same sites (Appendix~\ref{app:llm-experiments}).

\paragraph{Distillation protocol.}
We compare seven HCD configurations ($B$, $BP$, $BC$, $BS$, $BPS$, $BPC$, $BPCS$), DIITO, and Circuit Distillation over three runs. All nine methods share the student initialization, training pairs, writing practice, update counts, and two teacher answer distributions per example. HCD varies which interventions supply those distributions. DIITO uses an intermediate swap on every pair. Circuit Distillation also receives attention-head representations.

\paragraph{Pre-distillation baseline.}
To measure what the student could already do, we evaluated the shared Qwen3.5-2B checkpoint once per task without an adapter or task-specific training. We used the same held-out pairs, prompts, and intervention sites as for the trained students. We measured this baseline after selection was complete.

\paragraph{Metrics.}
We measure total variation (TV) distance, $\tfrac12\sum_i|p_i-q_i|$, between teacher and student answer distributions. We average TV separately for ordinary answers ($B$), intermediate swaps ($P$), circuit ablations ($C$), and joint intermediate and context swaps ($S$), then weight the four means equally. Lower TV indicates closer agreement. We also score ordinary and swapped answers against the task rule.

\paragraph{Selection and independent evaluation.}
For each pretrained task and run, a configuration qualifies if mean TV on selection pairs is at most 0.25 in each family. We retain all qualifying configurations with the fewest supervised families, including ties. An empty set records a selection failure. We apply the same thresholds to the selected configurations and fixed $BPC$ and $BPCS$ on independent pairs. Table~\ref{tab:llm-runs} reports all ties without using held-out performance to break them. The controlled study uses the description lengths in Eq.~\eqref{eq:ucode}.

\section{Experimental Results}
\label{sec:results}
\subsection{Controlled Transformers}
\label{sec:controlled}
Table~\ref{tab:results} reports all eligible configurations across three runs. Without further training, we test the same students on held-out sequences with both regular and held-out masks. For each response, we average normalized Jensen--Shannon divergence within each mask group, take the largest group mean in each run, and average those values across runs. State error is required for sorting and diagnostic for count-less-frequency.

\begin{table}[htbp]
\centering\small
\caption{Controlled tasks: empirical selection and held-out errors. Counts show how many of the three runs had an alignment that met all thresholds. Bits give the shortest qualifying description per run; a single value means all three agreed. Lower errors are better.}
\label{tab:results}
{\setlength{\tabcolsep}{4pt}
\begin{tabular}{@{}llclrrrrr@{}}
\toprule
Task & Level & Pass & Bits & $D_B$ & $D_P$ & $D_C$ & $D_S$ & Readout \\
\midrule
Count-less-frequency & $B$ & 0 & --- & .0125 & .7072 & .9052 & .7144 & .4412 \\
 & $BP$ & 0 & --- & .0077 & .0204 & .9281 & .0190 & .0184 \\
 & $BPC$ & 3 & 695/389/695 & .0050 & .0274 & .0090 & .0123 & .0560 \\
\addlinespace
Frequency sorting & $B$ & 0 & --- & .0567 & .5469 & .6692 & .4851 & .6130 \\
 & $BP$ & 0 & --- & .0010 & .0102 & .7406 & .0074 & .0019 \\
 & $BPC$ & 3 & 1,399 & .0004 & .0106 & .0003 & .0077 & .0160 \\
 & $BPS$ & 0 & --- & .0006 & .0059 & .7403 & .0033 & .0028 \\
 & $BPCS$ & 3 & 1,400 & .0003 & .0066 & .0003 & .0025 & .0226 \\
\bottomrule
\end{tabular}}
\end{table}

\paragraph{What determines the selected level?}
On count-less-frequency, only $BPC$ met the empirical thresholds: adding the circuit objective to $BP$ reduced held-out circuit error from 0.9281 to 0.0090. On frequency sorting, the shortest qualifying $BPC$ and $BPCS$ alignments each cost 1,396 bits. Their level codes cost three and four bits. This one-bit difference selected $BPC$ in all runs despite lower state error for $BPCS$. A fixed $BPC$ rule gives the same choice on both controlled tasks. At tolerance 0.05, both tasks yield an empty certified set under the simultaneous 95\% upper bounds (Table~\ref{tab:ctrl-bounds}). The reported selections use empirical errors.

\Needspace{6\baselineskip}
\paragraph{Does fitting a correspondence explain the sorting result?}
For the state test, we replace the student's full residual vector at each masked position with the corresponding donor vector after attention in the first block. The fitted program subspace acts later, after that block's feed-forward network. Removing the fitted map left the answer scores (logits) after substitution unchanged on all 4,096 held-out queries in each run. Thus the $BPC$ state error (0.0077) reflects the student's own response to the substitution, independent of the fitted program map.

\Needspace{6\baselineskip}
\subsection{Pretrained Models on Arithmetic and Medical Tasks}
\label{sec:llm}
\begin{table}[htbp]
\centering\small
\setlength{\tabcolsep}{2.2pt}
\caption{Held-out teacher--student TV, averaged equally across the four response families. Pre denotes the student before distillation. We average three runs for each trained method. Bold marks the lowest distance in each row. CD denotes Circuit Distillation.}
\label{tab:llm-results}
\par\smallskip
\begin{tabular*}{\linewidth}{@{\extracolsep{\fill}}lrrrrrrrrrr@{}}
\toprule
Task & Pre & $B$ & $BP$ & $BC$ & $BS$ & $BPS$ & $BPC$ & $BPCS$ & DIITO & CD \\
\midrule
Difference--multiply & .6389 & .5731 & .2205 & .5547 & .1506 & .1782 & .1309 & \textbf{.1258} & .2111 & .6112 \\
Sum--divide & .6607 & .2059 & .1944 & \textbf{.1189} & .2000 & .1866 & .1371 & .1494 & .2343 & .4598 \\
Sum--multiply & .5993 & .5053 & .2715 & .4639 & .3975 & .2760 & .2926 & \textbf{.2610} & .3342 & .5757 \\
Maximum--add & .6134 & .6185 & \textbf{.0947} & .5184 & .2597 & .0963 & .1343 & .2505 & .1066 & .6004 \\
Amyloid/tau & .5987 & .5445 & .0581 & .1971 & .1682 & .2927 & .0242 & \textbf{.0211} & .1646 & .5797 \\
Medical scoring rule & .7309 & .5582 & \textbf{.2057} & .5728 & .2998 & .2378 & .2113 & .2540 & .2545 & .6386 \\
Mean arterial pressure & .6818 & .6161 & .5741 & .6037 & .5994 & .5122 & .5992 & .4828 & \textbf{.4671} & .6869 \\
\midrule
Math mean (4 tasks) & .6281 & .4757 & .1953 & .4140 & .2519 & .1843 & \textbf{.1737} & .1967 & .2216 & .5618 \\
Medical mean (3 tasks) & .6705 & .5730 & .2793 & .4578 & .3558 & .3476 & .2782 & \textbf{.2526} & .2954 & .6350 \\
Mean across tasks & .6462 & .5174 & .2313 & .4328 & .2964 & .2543 & \textbf{.2185} & .2207 & .2532 & .5932 \\
\bottomrule
\end{tabular*}
\end{table}

\paragraph{Which method matches the teacher most closely across tasks?}
$BPC$ had the lowest mean TV across tasks (0.2185), followed by $BPCS$ (0.2207). Compared with the pre-distillation baseline (0.6462), $BPC$ reduced mean TV by 66.2\%, with lower TV on all seven tasks (Table~\ref{tab:llm-results}). The best fixed setting varied by task. $BPCS$ led on sum--multiply, difference--multiply, and amyloid/tau, $BC$ on sum--divide, and $BP$ on maximum--add and the medical scoring rule. DIITO led on mean arterial pressure.

Paired comparisons show how the size and direction of the difference vary. For $BPC$ minus DIITO, the mean TV difference was $-0.1404$ on amyloid/tau (95\% interval $[-0.1433,-0.1375]$), $-0.0432$ on the scoring rule ($[-0.0599,-0.0269]$), and $+0.1321$ on mean arterial pressure ($[0.1081,0.1565]$). The intervals quantify variation across test pairs for the three observed runs (Appendix~\ref{app:llm-experiments}).

\paragraph{What does HCD selection add beyond always using $BPC$ or $BPCS$?}
HCD identified a qualifying setting in 13 of 21 task runs. On independent test pairs, every simplest choice passed in eight of those 13 runs. In a ninth, one of two tied choices passed. On the same 13 runs, fixed $BPC$ passed in seven and $BPCS$ in six. The eight-versus-seven comparison gives limited evidence of a general advantage over fixed $BPC$. The clearest task-level result is sum--divide: the simpler $BC$ choice passed on new pairs in all three runs. In the eight runs where selection returned no candidate, all settings also failed at least one held-out requirement (Table~\ref{tab:llm-runs}).

\Needspace{5\baselineskip}
\section{Discussion}
\label{sec:discussion}
\paragraph{Which supervision does a task need?}
$BPC$ had the lowest arithmetic mean TV (0.1737). $BPCS$ had the lowest medical-domain mean (0.2526), yet $BP$ led on the medical scoring rule (0.2057), and DIITO led on mean arterial pressure (0.4671). Even within arithmetic, $BC$ led on sum--divide and $BP$ on maximum--add. A low average can conceal failure on a particular intervention. We therefore distinguish the best mean score (Table~\ref{tab:llm-results}) from the simplest setting meeting each response threshold (Table~\ref{tab:llm-runs}). The differences below point to specific demands of the tasks and training examples; seven tasks cannot establish a domain-wide hierarchy.

\paragraph{What does the student already know before distillation?}
Across the four arithmetic tasks, the pretrained student computed 763 of 768 intermediate values correctly (99.35\%) but answered only 233 of 768 questions correctly (30.34\%). On sum--divide, for example, it added the numbers correctly all 192 times but chose the correct quotient only 28 times (Table~\ref{tab:pre-counts}). Getting the first step right did not guarantee that the student could use the result to finish the calculation.

\paragraph{Does better answer accuracy mean better reasoning?}
A student can become better at answering questions while becoming worse at using the intermediate results it computes. Across the seven tasks, behavioral distillation ($B$) increased accuracy on the original questions from 29.91\% to 89.29\%. However, when we changed an intermediate value and checked whether the student gave the correct answer for the new value, accuracy fell from 25.30\% to 18.48\%. With program and circuit supervision ($BPC$), the student achieved similar accuracy on the original questions (88.00\%) but much higher accuracy when the intermediate value changed (79.19\%, Table~\ref{tab:pre-comparison}). These findings show that matching the teacher's answers alone does not ensure that the student uses intermediate results in the same way as the teacher.

\paragraph{When did answer matching help?}
Sum--divide was the only task on which $B$ improved accuracy after an intermediate swap. Before training, the student gave the correct answer for the substituted sum in 45 of 192 cases (23.44\%). After $B$ training, the students did so in 528 of 576 cases (91.67\%) across three runs. All trained students on this task also practiced answering with original and edited sums. The $B$ students still differed from the teacher under circuit ablation (mean TV 0.448). Adding circuit supervision reduced this distance to 0.209, and $BC$ passed all four tests in each run (Tables~\ref{tab:llm-runs} and~\ref{tab:llm-accuracy}).

\paragraph{What does circuit supervision add?}
Frequency sorting shows what supervision on the circuit adds. With the same number of training updates, $BP$ students reproduced the effect of substituting a state, but their error when a circuit was blocked was 0.7406. Adding a state objective ($BPS$) improved state agreement while leaving circuit error almost unchanged (0.7403). Adding a circuit objective instead ($BPC$) reduced circuit error to 0.0003 and preserved the required state response. The narrower student could therefore meet both requirements without a separate state objective. Adding that objective to $BPC$ further reduced state error, but both configurations had already met the empirical thresholds; HCD selected $BPC$ because its description was shorter (Table~\ref{tab:results}).

On amyloid/tau, $B$ students classified all 576 ordinary cases correctly, yet gave the prescribed answer on none of the 576 intermediate swaps. $BP$ and $BPC$ gave the prescribed answer on every swap, including joint swaps of amyloid status and tau context. Adding the circuit objective reduced mean ablation TV from 0.231 to 0.090. $BPC$ thus preserved a further property of the teacher even where the two students had identical accuracy (Tables~\ref{tab:llm-results} and~\ref{tab:llm-accuracy}).

\paragraph{Teacher agreement and task accuracy.}
Maximum--add illustrates why we report both metrics. $BP$ gave the correct answer on every ordinary question and every single and joint swap, yet its mean circuit-ablation TV was 0.376. The circuit test asks how the student responds when part of its computation is blocked, a property that correct answers alone cannot establish. Conversely, matching the teacher can reproduce a teacher error. On mean arterial pressure, the teacher gave the prescribed answer on 91 of 96 swaps toward a higher pulse pressure and 95 of 96 toward a lower one (Table~\ref{tab:llm-accuracy}).

\paragraph{What can we learn when no level qualifies?}
The eight runs with no selection help localize the difficulty. On sum--multiply, all seven settings missed the intermediate-swap threshold in each run. On mean arterial pressure, all seven missed both the swap and ablation thresholds in each run. On difference--multiply, every setting missed the ablation threshold in the third run. These diagnoses distinguish difficulty using a substituted value from difficulty reproducing the effect of blocking a circuit (Table~\ref{tab:llm-runs}).

\Needspace{5\baselineskip}
\section{Conclusion}
The scientific contribution of HCD is to make the choice of reasoning supervision testable. We first specify which changes to an intermediate, circuit, or state the student should track. We then compare students trained with different objectives on these shared requirements.

In the controlled study, \UCMDL{} ranks empirically adequate teacher--student alignments by description length. On frequency sorting, $BPC$ and $BPCS$ both passed. Their alignment costs matched, and the shorter level code favored $BPC$ by one bit. State supervision further reduced state error, but the prescribed state response was already within tolerance. The simultaneous 95\% upper bounds did not certify any controlled candidate at the 0.05 tolerance.

In the pretrained study, fixed sites let us compare candidates by the number of supervised response families. The task rule and the student's prior training both matter. On sum--divide, practice with edited sums already elicited the desired intermediate response, and circuit supervision closed the remaining gap. On amyloid/tau, ordinary classification concealed a complete failure to use the substituted biomarker. On mean arterial pressure, every HCD configuration missed the swap and ablation thresholds on selection pairs in all three runs. These outcomes motivate testing each response separately and allowing selection to return no qualifying candidate.

The evidence supports choosing supervision for a specified student, candidate family, set of intervention sites, and tolerance. A simpler candidate can meet every tested requirement, and a failed requirement can identify a reasoning response that ordinary accuracy conceals. Whether full \UCMDL{} alignment selection improves pretrained distillation over fixed $BPC$ remains open. Testing that claim requires applying both procedures to the same pretrained candidates and evaluating their selections on independent interventions.

\clearpage
\subsection*{AI use statement}
AI assistants supported literature search, code implementation, interpretation of results, drafting, and language revision. The authors are responsible for the content of this manuscript.

\subsection*{Ethics statement}
Causal distillation transfers specified computational dependencies from a teacher to a student. These dependencies can include errors and undesirable behavior. Applications should therefore evaluate task correctness, harmful responses, and relevant safety outcomes alongside teacher agreement.

\subsection*{Reproducibility statement}
Section~\ref{sec:method} defines the supervision hierarchy, causal requirements, selection rule, and finite-family bound. Appendix~\ref{app:objectives} specifies intervention operators and training objectives; Appendix~\ref{app:selection} gives the description-length code and the bound's derivation. Appendix~\ref{app:experiments} reports the controlled-study protocol, and Appendix~\ref{app:llm-experiments} reports the pretrained protocol, task-level results, and variation across runs.

\begingroup
\raggedright
\bibliography{references}
\endgroup
\bibliographystyle{iclr2027_conference}

\clearpage
\appendix
\section*{Appendix: Supplementary Material}
\section{Interventions and Training Objectives}
\label{app:objectives}
\subsection{Program and State Substitutions}
An intervention query $\xi=(x_b,x_d,j)$ specifies a base input, a donor when needed, and the intervened variables or routes. A program intervention replaces a variable's update with its donor value and recomputes descendants. Simultaneous substitutions use values from the same unmodified donor computation. An undefined intervened answer is assigned to the additional answer class $\bot$.

Equation~\eqref{eq:swap} defines the substitution of donor coordinates into a base activation for model $m$ and variable $v$. Teacher and student each use donor activations from their own computation. Both the base and donor computations contribute to student optimization. Independently substituted variables at the same site use orthogonal subspaces; overlapping subspaces require a specified substitution order. These conventions determine the joint intervention when several variables are changed together.

The alignment $\Phi_m$ specifies sites, subspaces, circuit-role assignments, and semantic readouts. A readout $\alpha_{m,v}$ decodes a variable from its assigned coordinates for supervision and evaluation. The model's own downstream computation produces the answer. Interventions act on internal representations before the model computes its answer scores (logits).

\subsection{Behavior and Program Losses in the Controlled Study}
For task labels $y$ and program responses $q_P^j$ in the compiled-transformer study, the losses are
\begin{align}
\mathcal L_B&=\E_{(x,y)}\left[-\log q_S(y\mid x)
+\lambda_{\rm KD}\KL(q_T^0\Vert q_S^0)\right],
\label{eq:behavior}\\
\mathcal L_P&=\E_{\mu_P}\left[\KL(q_P^j\Vert q_S^j)
+\frac{\eta}{|\mathcal V_\star|}\sum_{v\in\mathcal V_\star}
\ell_v\bigl(\alpha_{S,v}(Z_S^j),z_{P,v}^j\bigr)\right].
\label{eq:programloss}
\end{align}
$Z_S^j$ denotes the student's intervened intermediate representations, $z_{P,v}^j$ is the program's semantic target, and $\mathcal V_\star$ is the set of required variables. Categorical targets use cross entropy; a numerical target with range $[a_v,b_v]$ uses squared error normalized by $(b_v-a_v)^2$. The program answer is deterministic in the controlled tasks, so its KL term is cross entropy. All training divergences use natural logarithms, and sequence losses average over non-BOS positions. When the ordinary teacher answer equals the task label, the two terms in $\mathcal L_B$ reduce to a rescaled cross-entropy loss.

\subsection{Circuit and State Losses}
A role $r$ maps to a set of model messages $E_{m,r}$. A block $B_R$ replaces the messages in $\bigcup_{r\in R}E_{m,r}$ with the prescribed reference values. Singleton and joint blocks use one shared assignment. Each model's reference values remain constant across the four response conditions of a circuit query.

For a program intervention $j$ and a role set $R$, the contrast $M_{m,R}$ is defined in Eq.~\eqref{eq:circuit-contrast}. The full circuit loss is
\begin{equation}
\mathcal L_C=\E_{\xi,R}\left[
\frac14\sum_{\substack{u\in\{0,j\}\\ b\in\{\varnothing,B_R\}}}
\KL(q_T^{u,b}\Vert q_S^{u,b})
+\gamma\norm{M_{T,R}-M_{S,R}}_2^2\right].
\label{eq:circuitloss}
\end{equation}
The contrast compares how a block changes the program intervention's effect. In the controlled runs, the circuit loss was the cross entropy of the student's predictions against the compiled teacher's answers after the designated circuit block. The pretrained $C$ objective likewise matched the answer distribution under the designated ablation. State supervision uses the additional state query family:
\begin{equation}
\mathcal L_S=\E_{\mu_S}\KL(q_T^j\Vert q_S^j).
\label{eq:stateloss}
\end{equation}
A distinct state objective requires a distinct query family or distinct teacher response targets. When its queries and targets coincide with the program targets, adding $\mathcal L_S$ reweights the same response constraint.

The alignment regularizer in Eq.~\eqref{eq:total} is
$\Omega(\Phi_S)=\sum_{v\in\mathcal V_\star}(\norm{W_{S,v}}_F^2+\norm{b_{S,v}}_2^2)$
for affine semantic readouts. The intervention bases remain orthonormal during optimization through QR orthonormalization.

\subsection{Controlled-Study Response and Semantic-State Errors}
All response errors use the normalized divergence
\begin{equation}
J(p,q)=\frac{\KL(p\Vert\bar p)+\KL(q\Vert\bar p)}{2\ln2},
\qquad \bar p=\tfrac12(p+q).
\label{eq:js}
\end{equation}
Per-position divergences are averaged within each sequence to give one bounded observation. For two point-mass answers, $J$ is zero for agreement and one for disagreement. When the student predicts answer probabilities using softmax, $J$ measures how far its distribution is from the teacher's, including the probability it assigns to the teacher's answer.

Circuit response error applies $J$ to the designated circuit intervention queries, using corresponding blocked roles and the same reference policy in both models. Singleton and joint blocks are sampled under the specified intervention distribution. Equation~\eqref{eq:circuitloss} gives the full interaction objective. Program response error $D_P$ compares teacher and student. Program adequacy additionally compares the student with the executable program's response $q_P^j$ and its semantic states. For categorical states, the bounded readout error $d_v$ is disagreement with the program state. For numerical states,
\begin{equation}
d_v(\widehat z,z)=\min\left\{1,\frac{|\widehat z-z|}{b_v-a_v}\right\}.
\label{eq:stateerror}
\end{equation}
The semantic-state criterion takes the maximum $d_v$ over required variables for each query, then averages over queries. It evaluates decoded intermediate values; $D_S$ evaluates the final answer distribution after a state intervention. These are separate criteria in $\mathcal K$. The student response tolerance of $0.05$ applies to the required teacher--student response errors and executable-program response error; the $0.10$ tolerance applies to the semantic-state readout criterion. Count-less-frequency uses $D_S$ as a diagnostic, while frequency sorting includes it in the adequacy decision.
These are the criteria of the general formulation. In the controlled study, we selected students using only the required thresholds for agreement between teacher and student responses, as specified in Section~\ref{sec:setup}.

\section{Description Length and Independent Selection}
\label{app:selection}
\subsection{The Joint Description}
\label{app:ucode}
The description in Eq.~\eqref{eq:ucode} expands as
\begin{equation}
\begin{aligned}
L_T(a)&=L_{\mathcal G}(P)+L_C(\mathcal C_T\mid P)
+L_{\Phi,T}(\Phi_T\mid P,\mathcal C_T),\\
L_{\rm UC}(c)&=L_T(a)+L_{\Phi,S}(\Phi_S\mid a,S).
\end{aligned}
\label{eq:codecomponents}
\end{equation}
The program code describes operations, dependencies, constants, and any additional intermediate variables. The circuit code records retained messages and their role assignments. Alignment codes record sites, ranks, subspaces, and readout parameters. Information determined by an earlier component is shared through conditioning. The model weights, task requirements, and common coding conventions are given when describing the correspondence.

The coding scheme uses a prefix integer code, indices within specified finite families, and quantized coefficients. All candidates share a program grammar, enumeration order, integer code, and quantization convention specified before selection. A circuit retaining $k$ of $N$ messages is described by $k$, an index of width $\lceil\log_2\binom Nk\rceil$, and the role assignments. Learned coefficients are represented at 8- or 16-bit precision in $[-8,8]$, with the precision and matrix dimensions also recorded. A decoded basis is orthonormalized by a deterministic QR decomposition. Adequacy is assessed using the represented map so that the evaluated correspondence matches its description.

Joint coding can favor a more detailed teacher description when it admits a simpler student alignment. It also distinguishes students trained with the same objectives when their correspondences have different complexity. The supervision configuration describes the training objectives, while the code length describes the realized causal correspondence. Equation~\eqref{eq:selection} minimizes this length over the evaluated adequate candidates.

\subsection{Teacher Validation and Student Alignment}
For the controlled tasks, the source program and its compiled computation identify the teacher's semantic variables and intervention sites. Validation checks ordinary outputs, intervened outputs, and intermediate values against the executable program. If a candidate retains only part of the teacher circuit, omitted messages are replaced by the prescribed references and the retained model must preserve the required responses. Alternative teacher alignments are compared with the same reference teacher interventions. Adequate descriptions realize every required operation.

For evaluation, each method uses the same data allocation and permitted alignment family. In the controlled study, we fit the program bases and readouts without changing the student's weights, using program intervention outputs and semantic targets for base, donor, and intervened sequences. For the sorting state test, we substitute the entire donor residual at a fixed site and score the student's resulting answers directly.

\subsection{Adequacy on an Independent Sample}
Condition on teacher validation, student training, alignment estimation, and any development choices. In Eq.~\eqref{eq:selectionbound}, $M$ counts the preselection realizations, $K$ counts the required bounded criteria, and $n_k$ counts independent observations from the specified law for criterion $k$. The confidence level is set by $\delta\in(0,1)$.
For each fixed candidate and criterion, Hoeffding's inequality bounds the probability that the expected error exceeds the empirical mean by $\epsilon$ by $\exp(-2n_k\epsilon^2)$ \citep{hoeffding1963}. Substituting $\epsilon=\sqrt{\ln(MK/\delta)/(2n_k)}$ gives a probability at most $\delta/(MK)$. A union bound over the candidate--criterion pairs yields simultaneous coverage at least $1-\delta$. On this event, every member of $\mathcal F_{\rm adq}$ satisfies all required expected-error tolerances, including the member chosen by description length.

Teacher criteria assessed on the same selection sample are included among the required bounds. The family size $M$ counts every trained-model/correspondence realization whose selection errors are compared. The value of $K$ counts individual bounded criteria, including program-answer and semantic-state checks.

Several interventions on one base can be averaged into one bounded observation; $n_k$ then counts independent base draws. With a separate donor pool, independent base and donor-index draws define the sampling distribution conditional on that pool. The unit of observation follows the sampling design: grouped interventions sharing a base contribute one observation, while independently sampled queries can be treated separately. Exact enumeration gives the error over the specified finite query population. A bound conditional on a fixed base or donor pool certifies expected error under that pool's query distribution.

A candidate is adequate when every required upper bound meets its tolerance. The bound accounts jointly for empirical error, sample size, and the number of candidates and criteria. Its coverage applies to the evaluated realizations under their specified intervention distributions. Table~\ref{tab:ctrl-bounds} distinguishes these upper bounds from the observed errors used for selection. Table~\ref{tab:results} reports errors for the same students, tested on independent examples without further training.

\section{Controlled-Study Details}
\label{app:experiments}
\subsection{Programs, Teachers, and Students}
Both tasks use the vocabulary $\{\texttt{a,b,c,d}\}$ and six positions following a beginning-of-sequence (BOS) token. Count-less-frequency uses histogram counts to compare token frequencies. Frequency sorting orders tokens by frequency-derived keys with Tracr's stable tie rule. The designated program quantities include histogram counts and, for sorting, the downstream sorting computation. BOS and padding are excluded from semantic intervention targets.

\begin{table}[ht]
\centering\small
\caption{Controlled models. The student feed-forward width is twice its residual width. Teacher parameter counts are those specified for the compiled models.}
\label{tab:models}
\begin{tabularx}{\linewidth}{@{}p{0.40\linewidth}YY@{}}
\toprule
Quantity & Count-less-frequency & Frequency sorting \\
\midrule
Teacher transformer blocks & 2 & 5 \\
Teacher heads / residual width & 1 / 29 & 1 / 82 \\
Teacher parameters & 4,287 & 109,356 \\
Student transformer blocks & 2 & 5 \\
Student heads / residual width & 2 / 12 & 4 / 32 \\
\bottomrule
\end{tabularx}
\end{table}

Students use GELU, learned positional embeddings, and zero dropout. Their attention masks match the teacher tasks, and their initial weights are independent of the compiler weights. A single affine readout per semantic variable is shared across sequence positions. Intervention sites are residual outputs after attention or feed-forward operations at the selected program, circuit, and state locations. Alignment subspace ranks are $\{2,4,8\}$, subject to the available width.

\subsection{Intervention Queries and Answers}
The compiled program identifies where each required variable is computed. Substitution occurs after that computation and before the variable's downstream use, followed by recomputation of all descendants. Under the primary sampling procedure, each base sequence is paired with a donor of the same length. Whole-sequence and single-position substitutions are distinguished. Teacher validation compares the program, named intermediate computations, and compiled-transformer responses, including self-substitutions and identity blocks.

Count-less-frequency answers use the bounded histogram-count classes; sorting answers use the four token classes. Both answer sets include $\bot$. The teacher is decoded as a deterministic function. Numerical outputs are assigned to the nearest allowed answer within $10^{-4}$; ambiguous or more distant values map to $\bot$. The student predicts a softmax distribution over the same answer classes. Reported response errors average over non-BOS positions and then over sampled queries.

Count-less-frequency requires $B,P,C$ responses. Sorting additionally requires a distinct state-intervention family, including joint substitutions beyond the single-variable program training distribution. State-response measurements for count-less-frequency are reported as a separate diagnostic. Every method uses the same required families and tolerances for its task.

\subsection{Data and Optimization}
Complete base sequences are assigned to disjoint data partitions before intervention donors are paired. Each sequence belongs to one partition. The partition roles are teacher-description construction (10\%), teacher validation (10\%), training (40\%), alignment estimation (10\%), development (10\%), selection (10\%), and test (10\%). Donors are drawn from separate pools within the corresponding partition. The reported sample counts refer to query examples, which may reuse sequences within a partition. The partition percentages describe assignment of base sequences; the query counts describe the subsequent sampling of base--donor interventions. For the confidence bound in Eq.~\eqref{eq:selectionbound}, $n_k$ follows the independent sampling unit described in Appendix~\ref{app:selection}.

\begin{table}[ht]
\centering\small
\caption{Training and evaluation settings specified for the controlled study. The response and semantic-state tolerances apply to different error definitions.}
\label{tab:settings}
\begin{tabularx}{\linewidth}{@{}p{0.37\linewidth}Y@{}}
\toprule
Quantity & Setting \\
\midrule
Optimizer & AdamW \\
Learning rates & $3\times10^{-4}$ for student weights; $10^{-3}$ for maps \\
Weight decay / gradient norm cap & $10^{-2}$ / $1$ \\
Batch size & 256 query examples \\
Training query examples & 12,000 \\
Alignment, development, selection, test & 2,048 query examples per partition \\
Training update range & 4,000--20,000 updates \\
Weights in the full objective & $\lambda_{\rm KD}=\lambda_P=\lambda_C=\lambda_S=\eta=\gamma=1$ \\
Readout regularization in Eq.~\eqref{eq:total} & $\lambda_{\rm map}=10^{-4}$ \\
Map ranks / coefficient precision & $\{2,4,8\}$ / 8 or 16 bits \\
Teacher error tolerances & $0.05$ for each required bounded error \\
Student error tolerances & $0.05$ for responses; $0.10$ for semantic-state readouts \\
\bottomrule
\end{tabularx}
\end{table}

The controlled study uses the same training data, batch size, and stopping schedule across methods (Table~\ref{tab:settings}). All count-less-frequency levels and the four intervention-trained sorting levels used 4,000 updates per run. The sorting $B$ baseline used 10,000--14,000 under the same stopping rule. In particular, $BPS$ and $BPCS$ had equal updates, but $BPCS$ received the additional circuit target on each example. We evaluate the separately trained behavioral baseline ($B$) against the same requirements. For each level, we test the alignment with the shortest description among those meeting the empirical thresholds. If none qualifies, we test the rank-six calibration map. We report the highest mean test error across three regular mask widths and one held-out mask group. For semantic readout error, we also take the maximum across base, donor, and intervened readouts.

\begin{table}[htbp]
\centering\small
\caption{Controlled selection by supervision level, with six coded maps per run. Counts give the number of maps that met all empirical thresholds in each run; ranges span the three runs. For each map, we take its largest error or upper bound across required responses and mask groups, then report the smallest such value across maps.}
\label{tab:ctrl-bounds}
{\setlength{\tabcolsep}{4pt}
\begin{tabular}{@{}llcrrr@{}}
\toprule
Task & Level & Pass counts & Tested bits & Observed error & 95\% upper bound\\
\midrule
Count-less-frequency & $B$ & 0/0/0 & 387--2577 & .8399--.9524 & .9183--1.0000\\
 & $BP$ & 0/0/0 & 388--2578 & .8514--.9716 & .9126--1.0000\\
 & $BPC$ & 4/5/5 & 389--2579 & .0076--.0161 & .0860--.0932\\
Frequency sorting & $B$ & 0/0/0 & 715--5145 & .5640--.7641 & .6459--.8461\\
 & $BP$ & 0/0/0 & 716--5146 & .7479--.7498 & .8298--.8318\\
 & $BPC$ & 3/3/3 & 717--5147 & .0067--.0103 & .0886--.0915\\
 & $BPS$ & 0/0/0 & 717--5147 & .7495--.7506 & .8315--.8326\\
 & $BPCS$ & 3/3/3 & 718--5148 & .0045--.0061 & .0863--.0881\\
\bottomrule
\end{tabular}}
\end{table}
With the teacher fixed, the variable code comprises the alignment and the supervision-level identifier. Equation~\eqref{eq:selectionbound} covers 18 maps and 12 response-by-stratum comparisons for count-less-frequency, or 30 maps and 16 comparisons for sorting, per run. At 95\% simultaneous coverage, the margin for the 682 width-six queries alone exceeds 0.05 on both tasks.

\section{Pretrained Task and Evaluation Details}
\label{app:llm-experiments}

We evaluate four arithmetic tasks, two medical calculations, and one amyloid/tau classification task (Table~\ref{tab:math-families}). In the simulated amyloid/tau cases, an amyloid ratio below the assay cutoff gives A$+$ and a tau measurement at or above its cutoff gives T$+$. For $P$, the donor supplies amyloid status and the recipient supplies tau status. For $S$, a second donor supplies the tau measurement. The medical scoring rule is a synthetic threshold calculation. For mean arterial pressure we used generated training cases and original questions from the \href{https://huggingface.co/datasets/nsk7153/MedCalc-Bench-Verified}{MedCalc-Bench Verified training release} for confirmation and testing. On 32 confirmation pairs of original notes, the teacher gave the prescribed swap answer on 31 of 32 in each direction. We evaluated the students on a separate set of 96 pairs.

\subsection{Base, Donor, and Counterfactual Answers}
For each question, its task family defines an intermediate function $f$ and a final-answer function $g$, as specified in Table~\ref{tab:math-families}. Let the base and donor intermediate values be $z_{\mathrm b}=f_{\mathrm b}(a_{\mathrm b},b_{\mathrm b})$ and $z_{\mathrm d}=f_{\mathrm d}(a_{\mathrm d},b_{\mathrm d})$. Their ordinary answers are $y_{\mathrm b}=g_{\mathrm b}(z_{\mathrm b},c_{\mathrm b})$ and $y_{\mathrm d}=g_{\mathrm d}(z_{\mathrm d},c_{\mathrm d})$. The program counterfactual keeps the base final step and substitutes the donor intermediate value:
\begin{equation}
y_{\mathrm{cf}}=g_{\mathrm b}(z_{\mathrm d},c_{\mathrm b}).
\end{equation}
The answer calculated after substitution is one of the four choices. We test both directions by exchanging the base and donor cases. In each of four choice orders, we normalize the probabilities over the four answer letters, then average by answer across orders. If a required intermediate is missing or unusable, the swap counts as incorrect. We retain the resulting answer distribution for TV.

\subsection{Identifying Neural States and Circuits}
Each model first writes its own intermediate result. We substitute residual vectors at the written tokens, aligning donor and recipient spans by their final token. The intermediate site is layer 7 during training and evaluation, except that all students use layer 0 for sum--divide evaluation. In joint swaps the second donor supplies the context representation at layer 0. We ablate feed-forward (MLP) outputs from the first written-value token through the answer. The teacher and student layers, respectively, are 48--63 and 18--23 on all four arithmetic tasks, 24--39 and 9--14 on amyloid/tau, and 59 and 21 on the scoring rule and mean arterial pressure. Layer indices start at zero.

We adapted the 27B teacher to each task using generated examples, chose circuits on development data, and confirmed their effects on separate pairs, in both directions. Direct edits, intermediate swaps, context swaps, and joint swaps each required at least 50\% accuracy. Intermediate swaps had to exceed unrelated-donor accuracy by at least ten percentage points, and joint swaps had to outperform either single swap in predicting the joint answer by the same margin. Blocking the circuit had to change the ordinary distribution by at least 0.02 TV and reduce the intermediate-swap effect by at least 0.05. We checked that substituting the same example preserved the response and that the four choices retained at least half the output probability. Confirmation used 24 reciprocal pairs per task, or 48 for amyloid/tau, with joint swaps on eligible pairs. Mean arterial pressure also had the independent original-note check above.

\subsection{Distillation Protocol}
Each task used 120 training pairs, a development pool of 72 pairs, 48 selection pairs, and 96 held-out pairs. The state panel retains a pair when the ordinary, two single-swap, and joint answers can occupy four distinct choices in both directions. The held-out state panels contained 84 pairs for difference--multiply, 83 for sum--divide, and 96 for each other task. We trained rank-eight student adapters using AdamW with four examples per update, 480 updates at $2\times10^{-4}$ and 80 with writing supervision at $5\times10^{-5}$. All methods received 4,480 teacher answer distributions per run, or 5,120 on sum--divide with 80 additional updates on original and edited sums. We computed a separate training loss for each of four answer orders.

For HCD, each example provides one ordinary target and a second target that cycles through $P$, $C$, and $S$ across training examples. When the setting omits that objective, the teacher supplies its ordinary answer on the same input and choices. DIITO receives an ordinary and an intermediate-swap target. Circuit Distillation receives two ordinary targets and also aligns two pairs of corresponding attention heads using centered kernel alignment, with adapter updates restricted to query and output projections. On sum--divide, student heads 3 and 1 in layer 11 matched teacher head 0 in layer 31. On the other tasks, two student heads in layer 15 matched teacher head 0 in layer 47: heads 0 and 1 on difference--multiply and maximum--add, 0 and 2 on sum--multiply, 1 and 4 on amyloid/tau, 1 and 2 on the scoring rule, and 0 and 3 on mean arterial pressure. All nine methods use the same evaluation sites, with no fitted evaluation map.

\subsection{Metric Interpretation}
For teacher and student answer distributions $p_x$ and $q_x$ on the same query $x$, total variation distance is
\begin{equation}
\operatorname{TV}(p_x,q_x)=\frac12\sum_i |p_x(i)-q_x(i)|\in[0,1].
\end{equation}
We compute mean TV within each of $B$, $P$, $C$, and $S$, then average the four means. Table~\ref{tab:llm-runs} gives distances for each run. Table~\ref{tab:llm-accuracy} reports accuracy against the task rules. For the paired 95\% intervals in Section~\ref{sec:llm}, we resampled the 96 reciprocal pairs 10,000 times, keeping both directions, all methods, and all three observed runs together. Each resample uses its eligible pairs for the state mean. The endpoints are the 2.5th and 97.5th percentiles.
\begin{table}[htbp]
\centering\fontsize{8}{9}\selectfont
\setlength{\tabcolsep}{1.8pt}
\caption{Held-out mean TV by run (lower is better). The final column uses separate selection pairs and lists every simplest setting with TV at most 0.25 in each family. If no setting qualifies, HCD selects none. We still test all seven settings on held-out pairs. Bold values meet all four held-out thresholds. CD denotes Circuit Distillation.}
\label{tab:llm-runs}
\begin{tabular}{@{}lrrrrrrrrrrl@{}}
\toprule
Task & Run & $B$ & $BP$ & $BC$ & $BS$ & $BPS$ & $BPC$ & $BPCS$ & DIITO & CD & Selected \\
\midrule
Difference--multiply & 1 & .5726 & .1579 & .5485 & .1541 & .1567 & .1365 & .1088 & .1348 & .6151 & BPC \\
 & 2 & .5698 & .1244 & .5526 & .1436 & .1093 & .1476 & .0975 & .2805 & .6063 & BPC \\
 & 3 & .5769 & .3793 & .5630 & .1541 & .2687 & .1087 & .1710 & .2180 & .6123 & None \\
\addlinespace[2pt]
Sum--divide & 1 & .2497 & .1896 & \textbf{.1197} & .2084 & .1905 & .1408 & .1662 & .2460 & .4579 & BC \\
 & 2 & .1697 & .2036 & \textbf{.1280} & .1868 & .1756 & \textbf{.1386} & \textbf{.1605} & .2205 & .4531 & BC \\
 & 3 & .1984 & .1899 & \textbf{.1090} & .2047 & .1937 & \textbf{.1319} & \textbf{.1215} & .2363 & .4685 & BC \\
\addlinespace[2pt]
Sum--multiply & 1 & .5021 & .3122 & .4651 & .4433 & .2411 & .3996 & .2534 & .3280 & .5767 & None \\
 & 2 & .5041 & .2562 & .4630 & .3359 & .3067 & .2267 & .2597 & .2625 & .5754 & None \\
 & 3 & .5098 & .2460 & .4636 & .4132 & .2802 & .2516 & .2698 & .4123 & .5749 & None \\
\addlinespace[2pt]
Maximum--add & 1 & .6379 & .0959 & .5351 & .0736 & .0663 & \textbf{.0325} & \textbf{.0241} & .1141 & .6005 & BPC \\
 & 2 & .6329 & .0993 & .4876 & .2823 & .1437 & .3398 & .3654 & .0750 & .5997 & None \\
 & 3 & .5847 & .0889 & .5326 & .4233 & .0788 & \textbf{.0307} & .3621 & .1307 & .6008 & BPC \\
\addlinespace[2pt]
Amyloid/tau & 1 & .5464 & \textbf{.0450} & .5126 & \textbf{.0444} & .4187 & \textbf{.0319} & \textbf{.0211} & .4063 & .5933 & BP, BS \\
 & 2 & .5440 & \textbf{.0573} & \textbf{.0284} & \textbf{.0440} & \textbf{.0436} & \textbf{.0196} & \textbf{.0225} & \textbf{.0439} & .5795 & BP, BC, BS \\
 & 3 & .5431 & .0721 & \textbf{.0502} & .4162 & .4158 & \textbf{.0212} & \textbf{.0198} & \textbf{.0437} & .5662 & BC \\
\addlinespace[2pt]
Medical scoring rule & 1 & .5560 & \textbf{.2209} & .5745 & .3564 & .3356 & .2099 & .2688 & .2108 & .6573 & BPC \\
 & 2 & .5620 & \textbf{.1913} & .5652 & .2483 & \textbf{.1803} & .2336 & .2451 & .3972 & .6274 & BPS, BPC \\
 & 3 & .5567 & .2048 & .5786 & .2946 & .1974 & .1904 & .2479 & \textbf{.1555} & .6310 & BPC \\
\addlinespace[2pt]
Mean arterial pressure & 1 & .6300 & .5599 & .6017 & .6036 & .5964 & .6262 & .4756 & .4469 & .6852 & None \\
 & 2 & .6245 & .5928 & .6050 & .5995 & .6051 & .6035 & .5976 & .4895 & .6870 & None \\
 & 3 & .5940 & .5697 & .6043 & .5950 & .3351 & .5679 & .3752 & .4650 & .6885 & None \\
\bottomrule
\end{tabular}
\par\smallskip\begin{minipage}{\linewidth}\footnotesize On selection pairs, every setting missed the intermediate-swap threshold in all three sum--multiply runs and both the intermediate-swap and ablation thresholds in all three pressure runs. Every setting missed the ablation threshold in difference--multiply run 3. On maximum--add run 2, different settings missed different criteria. No setting in these eight runs passed all four tests on held-out pairs.\end{minipage}
\end{table}

\begin{table}[htbp]
\centering\fontsize{8}{9}\selectfont
\setlength{\tabcolsep}{1.8pt}
\caption{Correct answers under the task rule, pooled over three runs. Ordinary rows count correct responses on the original question. The two counts on each swap row give correct answers for a higher and a lower donor intermediate, in that order. $P$ replaces the intermediate alone and $S$ also replaces the context.}
\label{tab:llm-accuracy}
\begin{tabular}{@{}llrrrrrrrrr@{}}
\toprule
Task & Test & $B$ & $BP$ & $BC$ & $BS$ & $BPS$ & $BPC$ & $BPCS$ & DIITO & CD \\
\midrule
Difference--multiply & Ordinary & 564 & 529 & 559 & 555 & 540 & 556 & 549 & 519 & 284 \\
 & $P$ & 2/1 & 244/229 & 10/3 & 258/255 & 240/256 & 270/262 & 263/276 & 240/245 & 80/92 \\
 & $S$ & 4/2 & 219/205 & 8/4 & 230/233 & 226/230 & 235/233 & 239/239 & 224/218 & 77/77 \\
\addlinespace[2pt]
Sum--divide & Ordinary & 559 & 559 & 566 & 558 & 563 & 559 & 552 & 537 & 391 \\
 & $P$ & 271/257 & 283/272 & 276/275 & 277/263 & 280/280 & 280/278 & 274/269 & 278/253 & 178/124 \\
 & $S$ & 240/228 & 243/232 & 238/240 & 237/239 & 237/239 & 244/229 & 239/234 & 233/207 & 150/148 \\
\addlinespace[2pt]
Sum--multiply & Ordinary & 551 & 555 & 556 & 518 & 535 & 523 & 533 & 499 & 280 \\
 & $P$ & 9/3 & 232/215 & 11/4 & 114/101 & 239/200 & 198/188 & 235/204 & 210/173 & 115/70 \\
 & $S$ & 8/4 & 242/192 & 12/1 & 168/166 & 256/196 & 213/174 & 250/198 & 212/164 & 99/68 \\
\addlinespace[2pt]
Maximum--add & Ordinary & 561 & 576 & 550 & 564 & 574 & 562 & 518 & 575 & 338 \\
 & $P$ & 10/8 & 288/288 & 13/17 & 210/211 & 288/287 & 236/222 & 182/174 & 287/287 & 47/50 \\
 & $S$ & 9/10 & 288/288 & 6/7 & 223/230 & 288/288 & 244/233 & 180/170 & 287/287 & 32/42 \\
\addlinespace[2pt]
Amyloid/tau & Ordinary & 576 & 576 & 576 & 484 & 393 & 576 & 576 & 514 & 270 \\
 & $P$ & 0/0 & 288/288 & 192/192 & 241/238 & 170/211 & 288/288 & 288/288 & 249/283 & 130/57 \\
 & $S$ & 0/0 & 288/288 & 192/192 & 241/246 & 167/216 & 288/288 & 288/288 & 248/281 & 138/81 \\
\addlinespace[2pt]
Medical scoring rule & Ordinary & 463 & 481 & 443 & 432 & 475 & 488 & 462 & 465 & 263 \\
 & $P$ & 42/43 & 236/235 & 45/30 & 207/216 & 230/232 & 238/242 & 220/219 & 226/222 & 91/121 \\
 & $S$ & 40/29 & 240/232 & 46/24 & 200/205 & 225/214 & 230/235 & 235/216 & 239/199 & 118/74 \\
\addlinespace[2pt]
Mean arterial pressure & Ordinary & 326 & 312 & 338 & 311 & 333 & 284 & 332 & 301 & 186 \\
 & $P$ & 43/56 & 113/129 & 41/53 & 43/61 & 107/118 & 105/98 & 117/168 & 140/213 & 82/62 \\
 & $S$ & 69/73 & 85/90 & 78/83 & 102/130 & 134/167 & 91/86 & 137/171 & 140/195 & 111/57 \\
\bottomrule
\end{tabular}
\par\smallskip\begin{minipage}{\linewidth}\footnotesize Ordinary counts are out of 576. Each $P$ direction is out of 288. Each $S$ direction is out of 252 on difference--multiply, 249 on sum--divide, and 288 elsewhere. The higher direction corresponds to A$-$ to A$+$ on amyloid/tau. Unusable substitutions count as incorrect.\end{minipage}
\end{table}

\clearpage
\subsection{Student Performance Before Distillation}
\label{app:pre-distillation}

After the study, we tested the original Qwen3.5-2B checkpoint (revision \texttt{15852e8c1636}) without any task-specific updates. The student generated its own intermediate values and supplied its own activations for every intervention. We used the same task-adapted teachers, prompts, intervention sites, and held-out pairs as in the original comparison. All selection decisions remained fixed.

\begin{table}[H]
\centering\small
\caption{Correct responses before distillation. We scored the written intermediate and the final answer separately on each original question. The last two columns give correct answers after intermediate ($P$) and joint ($S$) swaps, pooling both directions.}
\label{tab:pre-counts}
\par\smallskip
\begin{tabular*}{\linewidth}{@{\extracolsep{\fill}}lrrrr@{}}
\toprule
Task & Intermediate & Final answer & $P$ swap & $S$ swap \\
\midrule
Difference--multiply & 188/192 & 72/192 & 57/192 & 59/168 \\
Sum--divide & 192/192 & 28/192 & 45/192 & 48/166 \\
Sum--multiply & 191/192 & 66/192 & 65/192 & 46/192 \\
Maximum--add & 192/192 & 67/192 & 39/192 & 52/192 \\
Amyloid/tau & 97/192 & 54/192 & 43/192 & 51/192 \\
Medical scoring rule & 133/192 & 50/192 & 44/192 & 44/192 \\
Mean arterial pressure & 1/192 & 65/192 & 47/192 & 48/192 \\
\bottomrule
\end{tabular*}
\end{table}

The student produced a usable intermediate on every arithmetic and amyloid/tau question. A usable value could still be wrong. For example, on mean arterial pressure the student wrote a number in the required format on 185 of 192 questions, but only one matched the requested pulse pressure. Missing or unusable values prevented 12 intermediate swaps and 23 joint swaps on this task, and 16 intermediate swaps and 23 joint swaps on the medical scoring rule. These cases remain in the denominators in Table~\ref{tab:pre-counts}.

\begin{table}[H]
\centering\small
\caption{Mean held-out accuracy and teacher--student TV across seven equally weighted tasks. Pre denotes the shared starting checkpoint. We average three runs each for $B$ and $BPC$. Accuracy measures agreement with the task rule. Lower TV indicates closer agreement with the teacher.}
\label{tab:pre-comparison}
\par\smallskip
\begin{tabular*}{\linewidth}{@{\extracolsep{\fill}}lrrrrrrr@{}}
\toprule
& \multicolumn{3}{c}{Accuracy (\%) $\uparrow$} & \multicolumn{4}{c}{TV $\downarrow$} \\
\cmidrule(lr){2-4}\cmidrule(l){5-8}
Student & Ordinary & $P$ swap & $S$ swap & $B$ & $P$ & $C$ & $S$ \\
\midrule
Pre & 29.91 & 25.30 & 27.08 & 0.7122 & 0.7244 & 0.4250 & 0.7233 \\
$B$ & 89.29 & 18.48 & 19.60 & 0.1222 & 0.7883 & 0.3756 & 0.7835 \\
$BPC$ & 88.00 & 79.19 & 78.47 & 0.1365 & 0.2431 & 0.2501 & 0.2443 \\
\bottomrule
\end{tabular*}
\end{table}

\paragraph{Change in teacher agreement.}
Relative to the starting checkpoint, mean TV fell by 0.1288 under $B$ (paired 95\% interval $[0.1218,0.1358]$) and by 0.4277 under $BPC$ ($[0.4199,0.4352]$). For each of 10,000 bootstrap draws, we resampled 96 reciprocal pairs independently within each task. We kept both directions, the baseline predictions, and all three trained runs together for each pair. We recomputed the four family means using the eligible pairs for $S$, then averaged the reductions equally across tasks. The 2.5th and 97.5th percentiles give intervals for variation across test pairs, conditional on these tasks and runs.

The comparison with the original checkpoint measures the effect of the full training procedure, including writing practice. Comparing $B$ with $BPC$ holds that practice and the number of teacher answers fixed while varying program and circuit supervision.

\paragraph{Interpreting circuit ablations.}
Before distillation, the student missed at least one of the four TV thresholds on every task. A low TV for a single family can also be misleading when little probability falls on the four answer letters. On amyloid/tau, ablation TV was 0.1723 before training, but the combined probability of the four letters averaged only 0.0632 when we took the minimum over answer orders for each question. The reported TV describes how the model divided this probability among the four choices.

\end{document}